\documentclass[11pt,twocolumn]{article}
\usepackage[a4paper,margin=1.9cm,top=1.8cm,bottom=2.0cm,columnsep=0.7cm]{geometry}
\usepackage[T1]{fontenc}
\usepackage[utf8]{inputenc}
\usepackage{newtxtext,newtxmath}
\usepackage{microtype,graphicx,booktabs,xcolor,titlesec,caption,enumitem,fancyhdr}
\usepackage[round]{natbib}
\usepackage[hyphens]{url}
\usepackage{flushend}
\usepackage{hyperref}
\definecolor{coregreen}{HTML}{01BC2B}
\definecolor{deepgreen}{HTML}{09781B}
\definecolor{slate}{HTML}{0F172A}
\definecolor{coolgrey}{HTML}{64748B}
\hypersetup{colorlinks,allcolors=deepgreen,pdftitle={tabrun: A Speedrun for Tabular Foundation Models},pdfauthor={Markus Herre},pdfsubject={Technical report, CORE Labs, TU Clausthal},pdfkeywords={tabular foundation models, in-context learning, speedrun, pretraining}}
\titleformat{\section}{\sffamily\bfseries\large\color{slate}}{\thesection}{0.6em}{}
\titlespacing*{\section}{0pt}{1.6ex plus .4ex}{0.7ex}
\titleformat{\paragraph}[runin]{\sffamily\bfseries\small\color{slate}}{}{0pt}{}[.]
\titlespacing*{\paragraph}{0pt}{0.9ex plus .3ex}{0.6em}
\setlist{nosep,leftmargin=1.3em}
\newcommand{\agent}{\textsuperscript{$\dagger$}}

\begin{document}
\twocolumn[{%
\begin{center}
  \href{https://www.core-network.ai/}{\includegraphics[height=12mm]{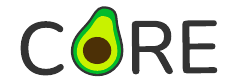}}\par\vspace{4mm}
  {\sffamily\bfseries\LARGE\color{slate} tabrun: A Speedrun for Tabular Foundation Models\par}\vspace{3.5mm}
  {\large Markus Herre\par}\vspace{1mm}
  {\normalsize \href{https://www.core-network.ai/}{CORE Labs} (\textbf{CO}gnitive \textbf{RE}search), TU Clausthal, Germany\par}\vspace{0.5mm}
  {\small \href{mailto:markus.herre@tu-clausthal.de}{markus.herre@tu-clausthal.de}\quad$\cdot$\quad December 2026\quad$\cdot$\quad \url{https://github.com/m-herre/tabrun}\par}\vspace{3mm}
  {\color{coregreen}\rule{\textwidth}{1.2pt}}\par\vspace{2.5mm}
  \begin{minipage}{0.9\textwidth}\small
  \textbf{\textsf{Abstract.}}
  Pretraining is slow and expensive, and this slows down research on tabular foundation models.
  We present tabrun, a speedrun for these models.
  A run trains an in-context classifier from random weights, and it uses only synthetic tables.
  The clock stops when the model matches the average error of default CatBoost on 98 real classification tasks.
  The first record took 3.06 hours on two RTX PRO 6000 GPUs.
  The current record takes 139 seconds, which is 79 times faster.
  The current record needs 4.5 times fewer training steps, and each step takes 17.5 times less time.
  This report gives the rules, the nine records, and the changes that made the runs faster.
  The code, the logs and all records are public.
  \end{minipage}\par\vspace{3mm}
  {\color{coregreen}\rule{\textwidth}{0.5pt}}
\end{center}
\vspace{1mm}
\begin{center}
  \includegraphics[width=0.9\textwidth]{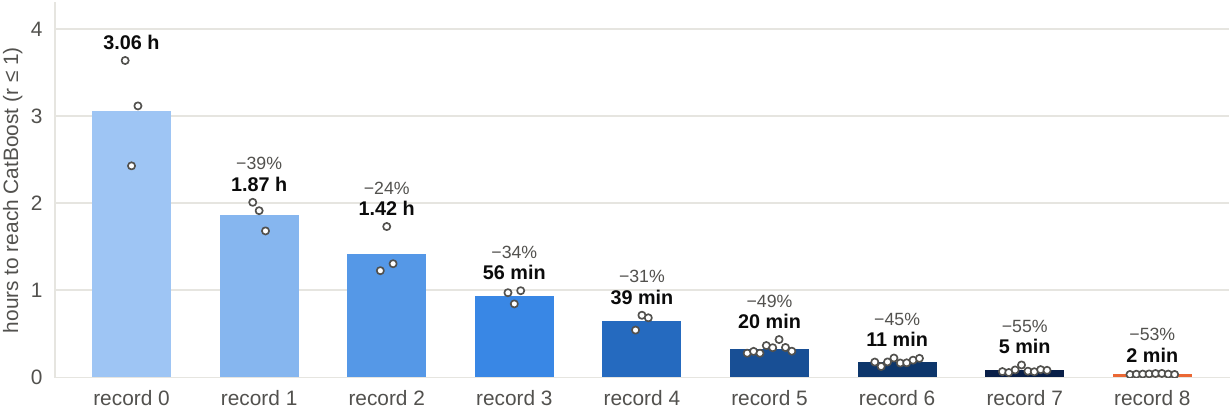}
  \captionof{figure}{\textbf{The time to match CatBoost fell from 3.06 hours to 139 seconds.} Each bar is the mean time of one record on two RTX PRO 6000 GPUs. Each dot is one seed. Records 0--4 have 3 seeds. Records 5--8 have 8 seeds.}\label{fig:records}
\end{center}\vspace{2mm}
}]
\thispagestyle{fancy}

\section{Introduction}

A tabular foundation model predicts the labels of a new table in one forward pass.
It reads the labelled rows as context and does no training on the new table \citep{hollmann2023tabpfn,hollmann2025tabpfn}.
The model learns this skill during pretraining on synthetic tables.

Pretraining is the slow part of the research.
A new idea for the architecture, the data or the optimizer needs a new pretraining run.
If this run takes days, a small team can test only a few ideas.

A speedrun makes this problem a competition.
It fixes a target and measures the time to reach the target.
Each new record starts from the code of the last record, so the improvements add up.
This format works well for language models \citep{jordan2024modded} and for small tabular models \citep{ozturk2026speedrunning}.

tabrun applies the format to a current architecture and a stronger target.
The model starts from the small Kumo Tabular architecture \citep{qu2026kumo}.
The synthetic tables come from the TabICLv2 prior \citep{qu2026tabiclv2}.
The target is CatBoost with default parameters \citep{prokhorenkova2018catboost}, which is a strong and common baseline.

In 67 days, nine records decreased the time from 3.06 hours to 139 seconds (Figure~\ref{fig:records}).
A researcher can now test an idea in minutes.

\begin{table*}[t]
\centering\footnotesize\setlength{\tabcolsep}{4.5pt}
\caption{\textbf{Fewer steps and faster steps both contribute to the speed.} Time and steps are means over all seeds. ``ms/step'' is the mean time divided by the mean number of steps, so it includes the start of the run. An automated search with LLM agents found the records with~\agent. All dates are in 2026.}\label{tab:records}
\begin{tabular}{@{}clrrrl@{}}
\toprule
\# & Date & Time & Steps & ms/step & Main changes \\
\midrule
0 & 17 Oct & 3.06 h & 11,583 & 952 & Small Kumo Tabular architecture, TabICLv2 prior, Muon \\
1 & 17 Oct & 1.87 h & 10,750 & 626 & Batched Muon, compiled training, one loss synchronization per step \\
2 & 17 Oct & 1.42 h & 8,083 & 633 & More binary tables in the prior, shorter schedule, BF16 products in Muon \\
3\agent & 19 Oct & 56.3 min & 6,833 & 494 & Three-layer cell embedding, a training phase with longer tables, more prior workers \\
4\agent & 30 Oct & 38.8 min & 5,667 & 411 & Raw cell values as an input, Muon as one CUDA graph, replay of tables \\
5 & 11 Nov & 19.8 min & 3,844 & 309 & Column rules at prediction, regional compilation, efficient attention \\
6 & 11 Nov & 10.9 min & 5,094 & 128 & Fewer cell tokens for wide tables early in training, batch size 32 \\
7\agent & 23 Nov & 4.9 min & 4,281 & 69 & Rank and class evidence as inputs, 8 in-context layers, half-width cell layers \\
8 & 23 Dec & 2.3 min & 2,563 & 54 & Shorter tables, fewer queries, parallel compilation, evidence from feature pairs \\
\bottomrule
\end{tabular}
\end{table*}

\section{The Speedrun}

\paragraph{Tasks}
The benchmark has 98 classification tasks from the lite version of BeyondArena \citep{purucker2026beyondiid}, which is part of TabArena \citep{erickson2025tabarena}.
There are 73 binary tasks and 25 multiclass tasks.
Each task uses its first split, which is random, grouped or temporal.
The training part and the test part have at most 10,000 rows each.
A table has at most 500 features.

\paragraph{Score}
The error of a task is $1-\text{ROC AUC}$ for binary tasks and the log-loss for multiclass tasks.
The score $r$ is the geometric mean of the error ratios between the model and CatBoost:
\begin{equation}
  r = \exp\Bigl(\tfrac{1}{98}\textstyle\sum_{t=1}^{98} \log \frac{e_t + 0.01}{e_t^{\text{CatBoost}} + 0.01}\Bigr).
\end{equation}
CatBoost has $r=1$, and a lower score is better.
The CatBoost error is the mean of three seeds with one fit each.

\paragraph{Clock}
The clock starts immediately before the training program starts.
It includes imports, compilation, the generation of all tables and all training steps.
The run writes a snapshot every 250 steps.
The time of a run is the time of its first snapshot with $r \le 1$.
The evaluation runs on a different GPU, and the clock does not include it.

\paragraph{Rules}
\begin{itemize}
  \item Each run starts from random weights.
  \item All training data is synthetic, and the run generates it while the clock runs.
  \item The model makes one forward pass for each task. Ensembles and training on the task are not permitted.
  \item The hardware is two RTX PRO 6000 GPUs, 64 CPU cores and 256~GB of memory.
  \item The evaluation code does not change. All other code can change.
\end{itemize}

\paragraph{Record rule}
A new record needs at least 8 seeds, and all of them must reach the target.
The record time is the mean of all seeds.
A one-sided Welch $t$-test compares the new times with the times of the last record, and it must give $p<0.05$.
Records 0--5 used an earlier rule with 3 seeds.
We measured record 5 again with 8 seeds, and this report uses the new measurement.

\section{The Records}

Table~\ref{tab:records} lists the nine records.
Two factors explain the total gain of $79\times$.
The number of steps decreased from 11,583 to 2,563, which is a factor of 4.5.
The time per step decreased from 952~ms to 54~ms, which is a factor of 17.5.

Most of the gain comes from faster steps.
Record 6 shows this clearly.
It needs more steps than record 5, but each step takes less than half of the time.

\begin{figure}[t]
  \centering
  \includegraphics[width=\columnwidth]{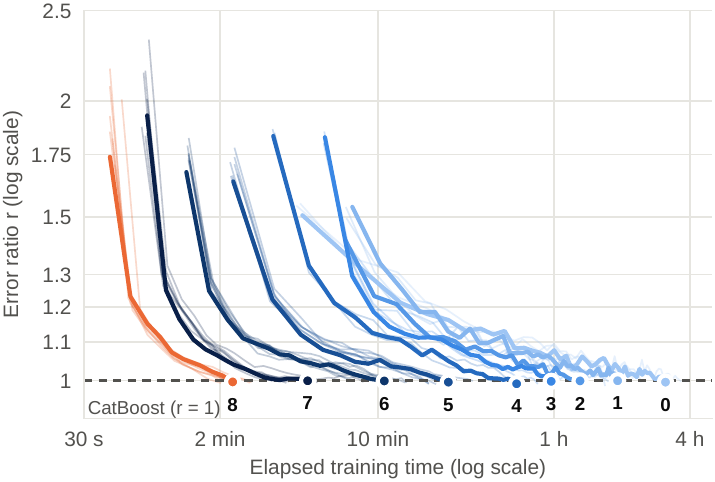}
  \caption{\textbf{A run uses most of its time for the last few percent.} Each line is one seed, and the number is the record. Bold lines are the seeds nearest to the mean time. Both axes are logarithmic.}\label{fig:curves}
\end{figure}

Figure~\ref{fig:curves} shows the score during training.
The score decreases quickly at the start and then slowly near the target.
A run uses most of its time for the last few percent.
Thus, a small improvement in quality can save much time.

\section{What Made the Runs Faster}

\paragraph{Remove work outside the model}
The first program lost much time in the optimizer, in data transfers and in synchronization.
Records 1 and 4 put the full Muon update \citep{jordan2024muon} into batched operations and then into one CUDA graph.
Record 4 also removed the synchronization between the CPU and the GPU in each step.
Compilation is also important in short runs.
Record 8 compiles parts of the model in parallel, and its first step ends after 31~s.

\paragraph{Use small tables first}
A model can learn the basic skill from small tables, and these tables are cheap.
In record 6, one token represents two or three columns of a wide table in the first 4,000 steps.
Record 8 starts with tables of 768 rows.
After 1,500 steps, the new tables have 512 to 4,096 rows.

\paragraph{Use each table more than once}
The CPU generates the synthetic tables, and this limits the speed of the training.
Thus, the run uses each group of tables again with a new column order, new class codes and a new context split.
In records 7 and 8, only one group in four is new.

\paragraph{Give the model useful inputs}
Tree models use the order of the values in a column.
Record 7 gives the model the same information, because each cell also contains its rank in the column.
Each cell also contains \emph{class evidence}, which shows the classes of the context rows with similar values.
Record 8 calculates this evidence for pairs and triples of columns at prediction.
The pairs and triples use weights that the model already has, so they add no training time.
At step 2,000, record 8 has $r=1.018$ and record 7 has $r=1.050$.

\paragraph{Prepare the columns}
Record 5 added fixed column rules at prediction.
They encode categorical columns with many levels, compress large numbers and mark missing values.
The rules are the same for all tasks, and they use only the labelled rows.

\section{The Current Record}

\paragraph{Model}
The model has 17.9 million parameters.
Three cell layers with a width of 64 read the table along the columns and along the rows.
They make one token for each row.
Eight in-context layers with a width of 512 then process these tokens.
The first four layers update the context rows and the query rows.
The last four layers update only the query rows.
Query rows do not exchange information.

\paragraph{Training}
Each step uses 32 tables, 16 on each GPU.
A table has at most 384 query rows in training.
The optimizer is Muon with a learning rate of $1.2\cdot10^{-3}$, a short warm-up and a cosine schedule of 6,000 steps.
The evaluation uses an exponential moving average of the weights.

\begin{figure}[t]
  \centering
  \includegraphics[width=\columnwidth]{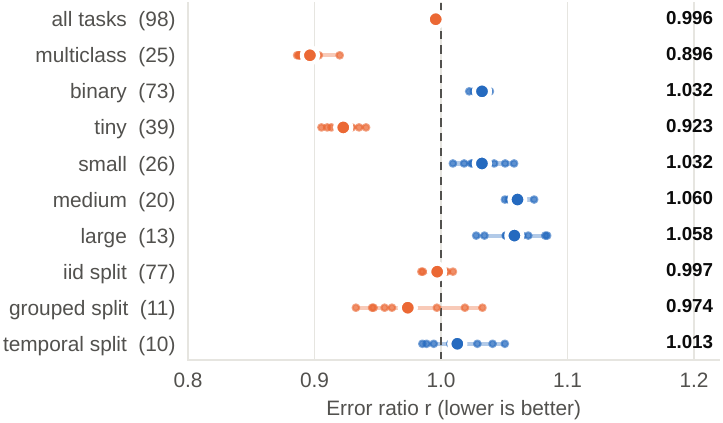}
  \caption{\textbf{Record 8 is best on multiclass tasks and tiny tables.} Large dots are means over eight seeds, and small dots are the seeds. A score below 1 is better than CatBoost. The number of tasks is in parentheses.}\label{fig:slices}
\end{figure}

\paragraph{Results}
The eight seeds need between 120~s and 164~s.
Figure~\ref{fig:slices} shows the score for groups of tasks.
The model is best on multiclass tasks, with $r=0.896$, and on tiny tables, with $r=0.923$.
CatBoost is better on binary tasks, where the model has $r=1.032$, and on large tables, where it has $r=1.058$.
The mean error of the eight seeds is lower than the CatBoost error on 46 of the 98 tasks.

\section{Search with LLM Agents}

An automated search with LLM agents found records 3, 4 and 7.
The agents changed the training code and the prior, started runs and compared the scores.
We then measured each candidate with the same rules as all other records.
A speedrun is a good task for such a search, because it has one number, fixed rules and short runs.
Shorter runs also make the search faster.

\section{Limits}

The 98 tasks are the target and also the development set, so later records can be partly specialized to them.
The clock stops at the first snapshot that reaches the target, and this snapshot can be better by chance.
The benchmark limits the size of the tables, and it contains only classification tasks.
We also tested record 7 with the official BeyondArena-lite protocol for classification, which uses all rows.
There it has an Elo of 968, compared with 1000 for default XGBoost and 1130 for default CatBoost.
Its median prediction time is 0.06~s for 1,000 rows, which is the shortest time of the 41 methods in that comparison.
All times are from one cluster, and a different CPU or GPU changes them.

\section{Related Work}

nanoTabPFN \citep{pfefferle2025nanotabpfn} is a short and readable version of TabPFN.
Its speedrun \citep{ozturk2026speedrunning} uses one L40S GPU and a fixed ROC AUC target on a part of TabArena.
Its best published record takes 0.92 minutes, which is 81 times faster than its baseline.
tabrun uses a larger architecture, generates its data during the run and compares each task with CatBoost.
It also adds a statistical test to the record rule.
The format and the Muon optimizer come from the modded-nanogpt project \citep{jordan2024modded,jordan2024muon}.

\section{Conclusion}

Two GPUs can train a tabular foundation model from random weights to the level of default CatBoost on this benchmark in 139 seconds.
Most of the gain comes from cheaper steps, and better inputs decrease the number of steps.
The repository contains the code, the logs and the results of each seed.
We invite other researchers to set the next record.

\paragraph{Use of AI tools}
AI assistants wrote much of the code and helped to write this report.
The author is responsible for the content.

{\small
\bibliographystyle{plainnat}
\bibliography{refs}

@inproceedings{hollmann2023tabpfn, title={{TabPFN}: A Transformer That Solves Small Tabular Classification Problems in a Second}, author={Hollmann, Noah and M{\"u}ller, Samuel and Eggensperger, Katharina and Hutter, Frank}, booktitle={International Conference on Learning Representations}, year={2023}}

@article{hollmann2025tabpfn, title={Accurate predictions on small data with a tabular foundation model}, author={Hollmann, Noah and M{\"u}ller, Samuel and Purucker, Lennart and Krishnakumar, Arjun and K{\"o}rfer, Max and Hoo, Shi Bin and Schirrmeister, Robin Tibor and Hutter, Frank}, journal={Nature}, volume={637}, number={8045}, pages={319--326}, year={2025}}

@inproceedings{qu2026tabiclv2, title={{TabICLv2}: A better, faster, scalable, and open tabular foundation model}, author={Qu, Jingang and Holzm{\"u}ller, David and Varoquaux, Ga{\"e}l and Le Morvan, Marine}, booktitle={International Conference on Machine Learning}, year={2026}}

@article{qu2026kumo, title={{NVIDIA} {Kumo} {Tabular}: Pushing the Accuracy-Efficiency Frontier for Tabular Prediction}, author={Qu, Jingang and Hudovernik, Valter and Jurkovi{\v{c}}, Martin and Lorenz, Cedric and Holzm{\"u}ller, David and Lopez, Federico and Gordeev, Dmitry and Nitta, Akihiro and Bendias, Ramona and Wong, Ardrian and Jain, Vedaant and Kothapalli, Vignesh and Titericz Junior, Gilberto and Leskovec, Jure and Fey, Matthias}, journal={arXiv preprint arXiv:2611.23001}, year={2026}}

@inproceedings{erickson2025tabarena, title={{TabArena}: A Living Benchmark for Machine Learning on Tabular Data}, author={Erickson, Nick and Purucker, Lennart and Tschalzev, Andrej and Holzm{\"u}ller, David and Mutalik Desai, Prateek and Salinas, David and Hutter, Frank}, booktitle={Advances in Neural Information Processing Systems, Datasets and Benchmarks Track}, year={2025}}

@inproceedings{purucker2026beyondiid, title={Beyond {IID}: How General Are Tabular Foundation Models, Really?}, author={Purucker, Lennart and Tschalzev, Andrej and Erickson, Nick and Blayer, Gioia and Holzm{\"u}ller, David and Arazi, Alan and Pfefferle, Alexander and Tajjar, Mustafa and Varoquaux, Ga{\"e}l and Hutter, Frank}, booktitle={Advances in Neural Information Processing Systems, Datasets and Benchmarks Track}, year={2026}}

@inproceedings{prokhorenkova2018catboost, title={{CatBoost}: unbiased boosting with categorical features}, author={Prokhorenkova, Liudmila and Gusev, Gleb and Vorobev, Aleksandr and Dorogush, Anna Veronika and Gulin, Andrey}, booktitle={Advances in Neural Information Processing Systems}, volume={31}, year={2018}}

@article{pfefferle2025nanotabpfn, title={{nanoTabPFN}: A Lightweight and Educational Reimplementation of {TabPFN}}, author={Pfefferle, Alexander and Hog, Johannes and Purucker, Lennart and Hutter, Frank}, journal={arXiv preprint arXiv:2511.03634}, year={2025}}

@article{ozturk2026speedrunning, title={Speedrunning Tabular Foundation Model Pretraining}, author={Ozturk, Salih Bora and Pfefferle, Alexander and Hutter, Frank}, journal={arXiv preprint arXiv:2606.03681}, year={2026}}

@misc{jordan2024muon, title={Muon: An optimizer for hidden layers in neural networks}, author={Jordan, Keller and Jin, Yuchen and Boza, Vlado and You, Jiacheng and Cesista, Franz and Newhouse, Laker and Bernstein, Jeremy}, year={2024}, howpublished={\url{https://kellerjordan.github.io/posts/muon/}}}

@misc{jordan2024modded, title={modded-nanogpt: Speedrunning the {NanoGPT} baseline}, author={Jordan, Keller and others}, year={2024}, howpublished={\url{https://github.com/KellerJordan/modded-nanogpt}}}
}
\end{document}